\documentclass{article}
\usepackage{spconf,amsmath,amssymb,graphicx,float,booktabs,multirow,cite,url,hyperref,placeins}
\hypersetup{hidelinks}
\DeclareUnicodeCharacter{00B1}{\ensuremath{\pm}}
\DeclareUnicodeCharacter{2212}{\ensuremath{-}}
\title{MDFNet: Multi-Dimension Fusion of EEG Features for Auditory Spatial Attention Decoding}
\name{\shortstack{Xiran Xu$^{\dagger 1,3}$ \quad Yujie Yan$^{\dagger 2,3}$ \quad
Songyi Li$^{1,3}$ \quad Linze Zheng$^{1,3}$ \\
Zifeng Zhang$^{2,3}$ \quad Mochu Dong$^{1,3}$ \quad Xihong Wu$^{1,3}$ \quad
Jing Chen$^{*1,2,3}$}}
\address{$^{1}$Speech and Hearing Research Center, School of Intelligence Science and Technology, Peking University\\
$^{2}$Center for BioMed-X Research, Academy for Advanced Interdisciplinary Studies, Peking University\\
$^{3}$National Key Laboratory of General Artificial Intelligence\\
$^{\dagger}$Equal contribution; $^{*}$Corresponding author: chenj@cis.pku.edu.cn}
\begin{document}
\ninept
\setlength{\tabcolsep}{0pt}
\maketitle
\setlength{\tabcolsep}{6pt}
\begin{abstract}
Auditory spatial attention decoding (ASAD) aims to identify the attended direction in multi-speaker environments using EEG signals. Although several ASAD algorithms report high decoding accuracy with within-trial evaluation strategies on specific EEG datasets, their performance typically declines significantly when the evaluation strategy deviates from predefined settings, revealing limited generalizability for practical applications. We propose MDFNet, a novel model that performs multi-dimension fusion of EEG signals across spatial, frequency-band, and temporal dimensions to extract key neural features associated with auditory spatial attention. Experiments on two ASAD datasets demonstrate that MDFNet consistently outperforms the compared baselines across various decoding window lengths, while reducing model complexity. Furthermore, analyses of region-restricted and single-band inputs reveal decoding patterns consistent with previous findings on auditory spatial attention, providing evidence that MDFNet captures task-relevant EEG information and supporting its design rationale. Code is available at \url{https://github.com/xuxiran/MDFNet}.

\end{abstract}

\section{Introduction}
In complex auditory scenarios, such as a cocktail party \cite{Cherry_1953}, humans can selectively focus on one speaker while ignoring others and background noise. Neuroscience research has indicated that spatial cues play a key role in this selective attention process. Previous studies have reported that the locus of attended speech can be identified through electroencephalography (EEG), as auditory spatial attention is neurally encoded in brain lateralization when the target and competing auditory streams are spatially separated \cite{Bednar_Lalor_2020,Deng_Choi_Shinn-Cunningham_2020}. Building on these insights, auditory spatial attention decoding (ASAD) methods have emerged to infer the listener's attentional focus using EEG, with promising applications in cognitively controlled hearing technologies \cite{Van_Eyndhoven_Francart_Bertrand_2017}.

Conventional ASAD methods, such as the Common Spatial Pattern (CSP) \cite{Geirnaert_Francart_Bertrand_2021a}, utilize linear modeling frameworks to process EEG signals. More recently, deep learning-based models, such as CNN-based models \cite{Vandecappelle_Deckers_Das_Ansari_Bertrand_Francart_2021} and attention-based models like XANet \cite{Pahuja_Cai_Schultz_Li_2023}, have significantly improved decoding performance, achieving over 90\% accuracy with 2-second decision windows in the KUL2016 dataset \cite{Biesmans_Das_Francart_Bertrand_2016} using the within-trial data splitting strategy. However, this strategy is believed to overestimate the decoding accuracy of ASAD methods due to overfitting to trial-specific features. Windows from the same trial share a class label, while EEG oscillation amplitudes can exhibit long-range temporal correlations \cite{Linkenkaer-Hansen_Nikouline_Palva_Ilmoniemi_2001}. With within-trial splitting, temporally related windows can occur in both training and test sets, potentially allowing models to exploit trial-specific patterns rather than features directly related to auditory spatial attention \cite{Puffay_Accou_Bollens_Monesi_Vanthornhout_hamme_Francart_2023,Rotaru_Geirnaert_Heintz_Ryck_Bertrand_Francart_2024,Xu_Wang_Xiao_Niu_Wang_Wu_Chen_2024}. When employing the leave-trials-out (LTO) splitting strategy, complete trials are held out for testing and empirical results show marked accuracy declines, indicating that current ASAD methods exhibit limited generalization performance.

Recent studies have also introduced different EEG representations and feature fusion mechanisms, including learnable spatial mapping \cite{Zhang_Ruan_Yuan_Du_Gao_Lu_2023} and capsule-based multi-direction detection \cite{Zhang_Zhang_Yasin_2026}. ASAD-DenseNet arranges EEG channels in a two-dimensional topographic map according to electrode positions \cite{Xu_Wang_Yan_Wu_Chen_2024}. DBPNet filters EEG signals into five frequency bands and late-fuses temporal features with differential-entropy-based spectral--spatial features \cite{Ni_Zhang_Fan_Pei_Zhou_Lv_2024}. DARNet extracts temporal--spatial features using dual attention and combines shallow and deep representations \cite{Yan_Fan_Zhang_Yang_Tao_Lv_2024}. ListenNet models dependencies across consecutive EEG windows and channels through spatiotemporal encoding, multi-scale temporal enhancement, and cross-nested attention \cite{fan2025listennet}. MHANet combines channel attention with multi-scale temporal and global attention, followed by spatiotemporal convolution \cite{li2025mhanet}. These approaches organize and fuse EEG features differently, but their generalization to unseen trials remains an important consideration.

Many ASAD models rely on two-dimensional (2D) EEG representations (time $\times$ EEG channels) \cite{Pahuja_Cai_Schultz_Li_2023}. Such arrays do not explicitly encode electrode topology or separate frequency bands, potentially limiting the joint learning of temporal, spatial, and band-specific information. Furthermore, late fusion integrates features only after largely separate extraction processes, which may limit cross-dimensional interactions during feature extraction. Iterative multi-dimension fusion has improved related EEG tasks \cite{Xu_Wang_Yan_Zhu_Zhang_Wu_Chen_2024}. To address these issues, we propose MDFNet, a multi-dimension fusion architecture that organizes EEG as a four-dimensional representation and progressively fuses information across time, scalp locations, and frequency bands to enhance the representation of auditory spatial attention-related information.

The major contributions of this paper are as follows:
\begin{itemize}
    \item We propose MDFNet, a lightweight ASAD model that fuses features across time, electrode locations, and frequency bands in 4D band-filtered EEG waveforms.
    \item We compare MDFNet with seven baselines on DTU2020 and KUL2016 under LTO evaluation at 0.5, 1, and 2 seconds and leave-one-subject-out (LOSO) evaluation at 0.5 seconds. With 0.03M parameters, MDFNet reaches 67.3\% and 79.6\% LTO accuracy at 0.5 seconds, exceeding the strongest baselines by 5.2 and 2.5 percentage points.
    \item Ablations assess the 4D input and fusion connections; regional and band-specific analyses characterize decodable information.
\end{itemize}

\section{MDFNet}
\label{sec:2}

\subsection{4D EEG Transformation}
\label{sec:2.1}

Let $E_{2D}\in\mathbb{R}^{T\times C}$ denote an EEG window, where $T$ is the number of time samples and $C$ is the number of channels. As shown in Fig.~\ref{Figure 1}a, each complete trial is filtered into five frequency bands before window segmentation: delta (1--4 Hz), theta (4--7 Hz), alpha (8--13 Hz), beta (14--29 Hz), and gamma (30--47 Hz). Stacking the corresponding band-filtered windows yields $E_{3D}\in\mathbb{R}^{S\times T\times C}$, where $S=5$. We then map the channel dimension to a two-dimensional grid according to scalp electrode positions and fill unoccupied locations with zeros \cite{Xu_Wang_Yan_Wu_Chen_2024,yan2024auditory}. The resulting input is $E_{4D}\in\mathbb{R}^{S\times T\times H\times W}$, where $H$ and $W$ are the height and width of the electrode grid.

\subsection{Multi-Dimension Fusion Network}
\label{sec:2.2}

\begin{figure}[!t]
  \centering
  \includegraphics[width=\columnwidth]{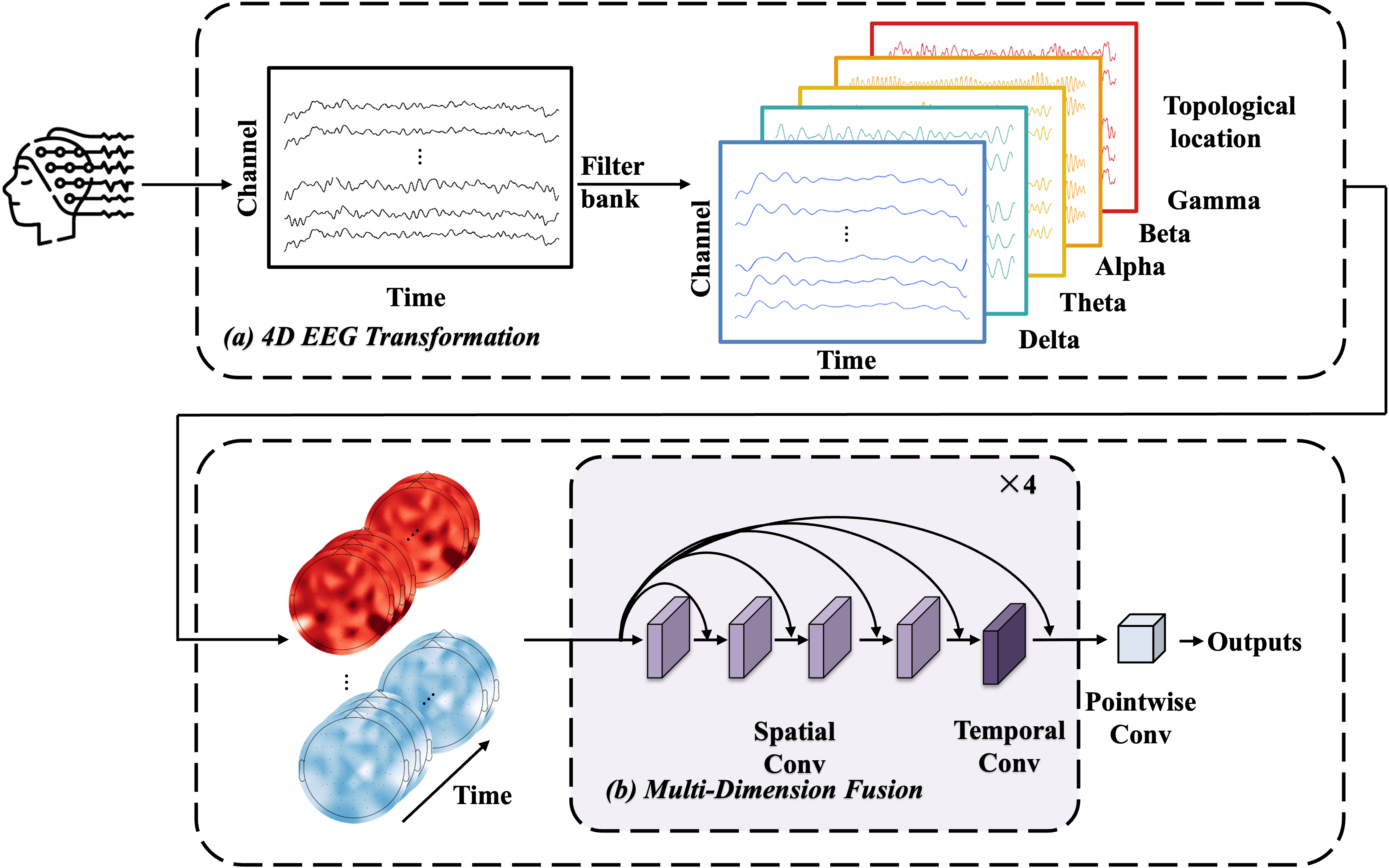}
  \caption{The framework of MDFNet for ASAD: (a) 4D EEG transformation organizes band-filtered waveforms by frequency band and electrode position; (b) multi-dimension fusion extracts joint features, followed by pooling and a fully connected classifier.}
  \label{Figure 1}
\end{figure}

The architecture is shown in Fig.~\ref{Figure 1}b. MDFNet first applies layer normalization over the spatial dimensions. The 64 electrodes occupy a $10\times11$ grid. Its main body contains four fusion blocks, each with four spatial convolutional layers followed by one temporal convolutional layer. With kernel dimensions ordered as $(T,H,W)$, a spatial layer uses layer normalization, Conv(1,3,3) with padding $(0,1,1)$, and ReLU. At each spatial layer, its input is concatenated with the new output along the feature-channel dimension before the next layer. The connections retain preceding features while aggregating information from frequency bands and neighboring electrode locations at every time sample.

The temporal layer applies layer normalization and ReLU before Conv(3,1,1) with padding $(1,0,0)$. It operates across adjacent time samples and halves the feature-channel count. The four blocks use input/dense-output/temporal-output channel widths $(10,30,15)$, $(20,40,20)$, $(25,45,22)$, and $(27,47,23)$, with a growth rate of 5. The normalized network input is concatenated with the preceding block output before the next block; the first block receives two copies of the normalized input. Thus, spatial aggregation alternates with temporal processing, and earlier features remain available to later blocks rather than being combined only at the classifier.

After the fourth block, its output is concatenated with the normalized input and reduced to one feature channel by Conv(1,1,1). A sigmoid activation is followed by average pooling along the temporal dimension. The resulting spatial feature map is flattened and passed to a fully connected classifier, which predicts whether attention is directed left or right for the input decision window. The implementation contains 30,534 trainable parameters for all three window lengths.

\section{Experiments}
\label{sec:3}
\subsection{Datasets}
\label{sec:3.1}
We evaluate MDFNet on subsets of DTU2020 and KUL2016, two datasets of EEG recorded during attention to competing speech.

\textbf{DTU2020:} The public dataset contains recordings from 22 normal-hearing and 22 hearing-impaired listeners \cite{Fuglsang_Märcher-Rørsted_Dau_Hjortkjær_2020}. We use 21 normal-hearing listeners and their 32 two-talker trials, each lasting about 44 seconds; a 21-listener subset excluding one interrupted recording was also used by Qiu et al. \cite{Qiu_Gu_Yao_Li_2023}. Competing speech was spatialized to $\pm90^{\circ}$ using head-related transfer functions, and EEG was recorded with a 64-channel BioSemi ActiveTwo system.

\textbf{KUL2016:} We use 64-channel BioSemi ActiveTwo recordings from 16 normal-hearing listeners \cite{Biesmans_Das_Francart_Bertrand_2016,Das_Francart_Bertrand_2020}. Our subset contains eight approximately six-minute trials per listener, or about 48 minutes. The protocol includes both HRTF-filtered speech simulating sources at $\pm90^{\circ}$ and dichotic speech presented separately to the two ears.

\subsection{Data Preprocessing}
\label{sec:3.2}
The same preprocessing is applied to both datasets. EEG is downsampled to 128 Hz and bandpass filtered from 1 to 50 Hz. For MDFNet, the five filters in Section~\ref{sec:2.1} operate on complete trials before window segmentation. Complete trials are then segmented into non-overlapping 0.5-, 1-, or 2-second decision windows, with the stride equal to the window length. Trial assignment to data partitions precedes window segmentation so that windows from one trial stay in the same partition.

\subsection{Baseline Models}
\label{sec:3.3}
We compare MDFNet with seven ASAD baselines: CNN \cite{Vandecappelle_Deckers_Das_Ansari_Bertrand_Francart_2021}, XANet \cite{Pahuja_Cai_Schultz_Li_2023}, DenseNet \cite{Xu_Wang_Yan_Wu_Chen_2024}, DBPNet \cite{Ni_Zhang_Fan_Pei_Zhou_Lv_2024}, DARNet \cite{Yan_Fan_Zhang_Yang_Tao_Lv_2024}, ListenNet \cite{fan2025listennet}, and MHANet \cite{li2025mhanet}. These models span channel-by-time convolution, spatially organized EEG inputs, and attention- or branch-based feature processing; we reproduce them under the evaluation protocol below.

\subsection{Implementation Details}
\label{sec:3.4}
We use LTO evaluation so that every complete trial is assigned to exactly one training, validation, or test partition. This prevents windows with the same trial label and temporally correlated features from crossing partition boundaries. Test accuracy therefore measures decoding on unseen trials rather than on held-out windows from trials used for optimization. All models are trained with cross-entropy loss.

For each dataset, one model is jointly trained on the subjects' training trials using four folds. After trials are reordered within each subject by alternating the two labels, fold $f$ uses quarter $f$ for testing, quarter $(f+1)\bmod4$ for validation, and the other two quarters for training. This gives 16/8/8 trials per subject on DTU2020 and 4/2/2 trials per subject on KUL2016 for every model. We evaluate 0.5-, 1-, and 2-second windows. Within each fold, accuracy is computed over all test windows pooled across subjects; we report the mean and sample standard deviation of the four fold accuracies. The checkpoint with the highest validation accuracy is used for testing.

We use seed 2025, batch size 128, and 50 epochs. Adam \cite{Kingma_Ba_2015} uses a learning rate of $10^{-3}$ and weight decay of 0.01. MDFNet has four fusion blocks with four spatial layers per block. Models are implemented in PyTorch and trained on A800 GPUs.

\subsection{Ablation Study}
\label{sec:3.5}
The ablations isolate two parts of MDFNet: the structured 4D input and the connections that carry features across fusion layers. To assess frequency-band decomposition, the first variant omits the five-band split while retaining the 1--50 Hz preprocessing in Section~\ref{sec:3.2}. To assess the benefit of retaining the within-window waveform, the second variant replaces time-domain samples with differential entropy (DE) \cite{Duan_Zhu_Lu_2013,Jiang_Chen_Jin_2022,Ni_Zhang_Fan_Pei_Zhou_Lv_2024}. This reduces the temporal dimension to one, so temporal average pooling is removed and Conv(3,1,1) is replaced by Conv(1,1,1). The third variant removes the concatenation connections to test the effect of reusing preceding features within and across blocks. Other training settings remain unchanged.

\section{Results}
\subsection{Auditory Spatial Attention Decoding Analysis}
Table~\ref{Table1} compares MDFNet with all seven baselines under the same LTO protocol. Each model is evaluated at three decision-window lengths on both datasets, allowing comparison of both short-window decoding and changes as more EEG is available per decision.

\begin{table}[H]
    \centering
    \setlength{\tabcolsep}{2.5pt}
    {\fontsize{9}{10}\selectfont
\begin{tabular}{@{}llccc@{}}
        \toprule
        \textbf{Dataset} & \textbf{Model} & \multicolumn{3}{c}{\textbf{Decoding accuracy (\%)}} \\
        \cmidrule(lr){3-5}
        & & \textbf{0.5 s} & \textbf{1 s} & \textbf{2 s} \\
        \midrule
        \multirow{8}{*}{DTU2020} & CNN & 58.0 ± 0.9 & 59.8 ± 1.2 & 60.9 ± 1.3 \\
        & XANet & 49.7 ± 0.3 & 49.5 ± 0.4 & 50.4 ± 1.2 \\
        & DenseNet & 49.8 ± 0.6 & 50.3 ± 0.4 & 49.8 ± 0.9 \\
        & DBPNet & 58.4 ± 5.8 & \underline{63.5 ± 2.7} & 65.3 ± 2.3 \\
        & DARNet & \underline{62.1 ± 2.7} & 63.2 ± 3.2 & \underline{65.4 ± 2.9} \\
        & ListenNet & 50.4 ± 1.1 & 50.1 ± 1.5 & 49.5 ± 0.7 \\
        & MHANet & 52.9 ± 5.9 & 54.7 ± 6.3 & 56.8 ± 8.4 \\
        & \textbf{MDFNet (ours)} & \textbf{67.3} ± \textbf{2.8} & \textbf{69.3} ± \textbf{2.6} & \textbf{70.7} ± \textbf{2.8} \\
        \midrule
        \multirow{8}{*}{KUL2016} & CNN & 54.3 ± 0.9 & 56.0 ± 1.0 & 57.6 ± 1.0 \\
        & XANet & 75.9 ± 2.9 & 76.9 ± 3.8 & 77.4 ± 4.2 \\
        & DenseNet & 76.8 ± 3.6 & 77.2 ± 1.9 & 77.8 ± 3.0 \\
        & DBPNet & 68.9 ± 4.5 & 70.7 ± 3.5 & 74.1 ± 2.4 \\
        & DARNet & 74.9 ± 5.1 & 73.9 ± 3.6 & 76.1 ± 4.2 \\
        & ListenNet & \underline{77.1 ± 2.4} & \underline{77.7 ± 2.4} & \underline{78.7 ± 1.9} \\
        & MHANet & 76.3 ± 2.5 & 76.7 ± 3.4 & 77.6 ± 2.9 \\
        & \textbf{MDFNet (ours)} & \textbf{79.6} ± \textbf{4.9} & \textbf{80.0} ± \textbf{3.7} & \textbf{81.6} ± \textbf{3.2} \\
        \bottomrule
    \end{tabular}
    }
    \caption{ASAD accuracy (\%) under LTO evaluation. Values are four-fold mean $\pm$ sample standard deviation. Bold and underlining indicate the highest and second-highest mean accuracy.}
\label{Table1}
\end{table} 

MDFNet obtains the highest mean accuracy on both datasets at every window length. On DTU2020, its advantage over the strongest baseline is 5.2, 5.8, and 5.3 percentage points at 0.5, 1, and 2 seconds, respectively. The corresponding margins on KUL2016 are 2.5, 2.3, and 2.9 points. MDFNet's mean accuracy rises with window length from 67.3\% to 70.7\% on DTU2020 and from 79.6\% to 81.6\% on KUL2016.

The contrast among baselines is also informative under trial separation. At 0.5 seconds on DTU2020, MDFNet exceeds CNN, XANet, DenseNet, DBPNet, DARNet, ListenNet, and MHANet by 9.3, 17.6, 17.5, 8.9, 5.2, 16.9, and 14.4 percentage points, respectively. XANet, DenseNet, and ListenNet remain around 50\% across all three DTU2020 windows, whereas their KUL2016 results differ considerably. Thus, accuracy under this protocol depends on both the dataset and the representation learned by the model; a strong result on one dataset does not imply comparable trial-separated performance on the other.

\subsection{Ablation Analysis}
Table~\ref{Table2} reports the three ablations. Without five-band decomposition, DTU2020 accuracy falls by 10.6, 11.9, and 9.4 percentage points at 0.5, 1, and 2 seconds. The corresponding KUL2016 reductions are 1.8, 1.3, and 2.8 points. Explicit frequency-band organization therefore contributes much more on DTU2020 than on KUL2016, although all six comparisons favor the full input.

Replacing waveform samples with differential entropy also lowers accuracy at every window length: by 7.3, 4.6, and 4.8 points on DTU2020 and by 8.3, 6.5, and 6.2 points on KUL2016. Compressing each band into a statistic removes within-window temporal variation available to the original network. Removing concatenation has a smaller but consistent effect, lowering DTU2020 accuracy by 0.6--2.4 points and KUL2016 accuracy by 0.5--2.2 points across the three windows. Together, these ablations support retaining band-resolved waveforms and repeatedly reusing preceding features during extraction.

\begin{table}[H]
    \centering
    \setlength{\tabcolsep}{2.5pt}
    {\fontsize{9}{10}\selectfont
\begin{tabular}{@{}llccc@{}}
        \toprule
        \textbf{Dataset} & \textbf{Model} & \multicolumn{3}{c}{\textbf{Decoding accuracy (\%)}} \\
        \cmidrule(lr){3-5}
        & & \textbf{0.5 s} & \textbf{1 s} & \textbf{2 s} \\
        \midrule
        \multirow{4}{*}{DTU2020} & w/o band split & 56.7 ± 3.2 & 57.4 ± 3.1 & 61.3 ± 1.5 \\
        & DE input & 60.0 ± 2.1 & 64.7 ± 2.3 & 65.9 ± 0.9 \\
        & w/o concat. & \underline{66.7 ± 2.3} & \underline{67.9 ± 2.0} & \underline{68.3 ± 3.1} \\
        & \textbf{MDFNet (ours)} & \textbf{67.3 ± 2.8} & \textbf{69.3 ± 2.6} & \textbf{70.7 ± 2.8} \\
        \midrule
        \multirow{4}{*}{KUL2016} & w/o band split & 77.8 ± 3.0 & 78.7 ± 3.2 & 78.8 ± 3.0 \\
        & DE input & 71.3 ± 2.3 & 73.5 ± 2.7 & 75.4 ± 3.0 \\
        & w/o concat. & \underline{78.2 ± 2.8} & \underline{79.5 ± 2.5} & \underline{79.4 ± 1.5} \\
        & \textbf{MDFNet (ours)} & \textbf{79.6 ± 4.9} & \textbf{80.0 ± 3.7} & \textbf{81.6 ± 3.2} \\
        \bottomrule
    \end{tabular}
    }
    \caption{Ablation accuracy (\%). Variants omit five-band decomposition, replace waveform input with DE, or remove concatenation connections. Values are four-fold mean $\pm$ sample standard deviation.}
\label{Table2}
\end{table}

\section{Discussion}
\label{sec:5}
\setlength{\dbltextfloatsep}{4pt}
\begin{figure*}[!t]
  \centering
  \includegraphics[width=\textwidth]{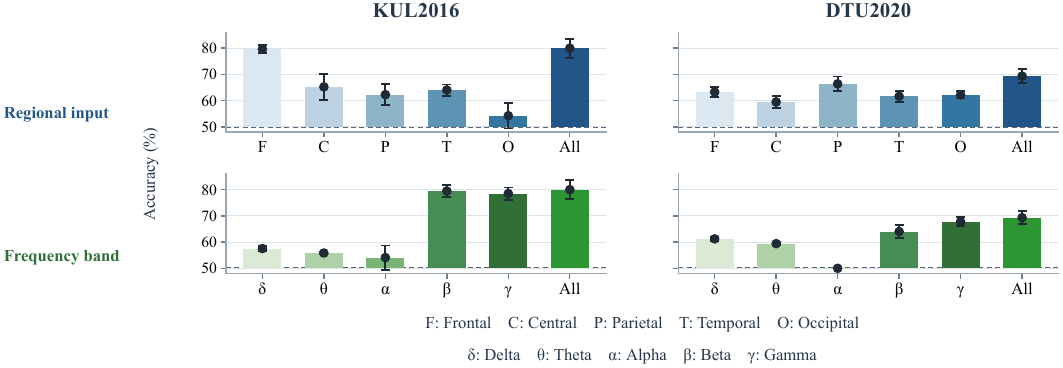}
  \vspace{-6pt}
  \caption{Regional (top row) and single-band (bottom row) decoding accuracy with 1-second windows on KUL2016 (left) and DTU2020 (right). Each condition is trained separately; markers and error bars show the four-fold mean and sample standard deviation.}
  \label{Figure 2}
\end{figure*}
\subsection{Spatial and Frequency-Band Input Analysis}
\label{sec:5.1}
For 1-second windows, we train MDFNet on one scalp region or one frequency band at a time, following EEG decoding analyses \cite{Song_Liu_Li_Shi_Wang_Gao_2024}. The same restriction applies to training, validation, and test inputs; accuracy reflects information retained by that region or band.

Frontal inputs yield the highest regional mean accuracy on KUL2016, whereas parietal inputs perform best on DTU2020 (Fig.~\ref{Figure 2}). The frontal result may reflect eye movements coupled to auditory attention \cite{Rotaru_Geirnaert_Heintz_Ryck_Bertrand_Francart_2024}; the parietal result is compatible with prior auditory spatial-attention findings \cite{Deng_Choi_Shinn-Cunningham_2020,Wöstmann_Herrmann_Maess_Obleser_2016}. Among single-band inputs, beta and gamma produce the highest mean accuracies, while the five-band input performs best on both datasets. The five-band result is consistent with the gain from five-band decomposition in Table~\ref{Table2}.

\subsection{Model Complexity}
Table~\ref{Table3} compares trainable parameter counts. MDFNet has 30,534 parameters (0.03M), approximately 2.6 times fewer than DARNet, 30 times fewer than DBPNet, and 2,470 times fewer than DenseNet. This compact model combines the decoding accuracies above with a small parameter footprint, relevant to storage-constrained deployment and EEG datasets with limited training material.

\begin{table}[H]
    \centering
    \begin{tabular}{cc}
        \toprule
        \textbf{Model}  &\textbf{Trainable Parameters}\\
        \midrule
        DenseNet \cite{Xu_Wang_Yan_Wu_Chen_2024}     & 75.48M\\
        DBPNet \cite{Ni_Zhang_Fan_Pei_Zhou_Lv_2024}     & 0.91M\\
        DARNet \cite{Yan_Fan_Zhang_Yang_Tao_Lv_2024}     & 0.08M\\
        \textbf{MDFNet (ours)}  & \textbf{0.03M}\\
        \bottomrule
    \end{tabular}
    \vspace{-6pt}
    \caption{Trainable parameter counts. M denotes one million ($10^6$).}
    \label{Table3}
\end{table}

\subsection{Cross-Subject Decoding}
LOSO evaluation measures cross-subject generalization within each dataset, extending the LTO setting from unseen trials to unseen listeners. At the subject level, the remaining subjects form the development set and the held-out target subject forms the test set. Within the source subjects, label-balanced trial reordering is applied before 75\% of complete trials are used for optimization and 25\% for checkpoint selection. All eight models use the same subject-wise partitions and the highest-validation-accuracy checkpoint rule from Section~\ref{sec:3.4}; target-subject data do not enter training, validation, or checkpoint selection. We evaluate only 0.5-second windows with seed 2025.

For each held-out subject, accuracy is computed over its test windows. Table~\ref{TableLOSO} reports the mean and sample standard deviation across 21 DTU2020 and 16 KUL2016 target subjects. MDFNet obtains the highest means, 60.7\% and 69.0\%, respectively, exceeding DBPNet and XANet by 2.4 and 0.8 percentage points. Its subject-level standard deviations are 10.1 and 17.9 points, showing substantial variation across listeners.

\begin{table}[H]
\centering
\setlength{\tabcolsep}{4pt}
\begin{tabular}{@{}lcc@{}}
\toprule
\textbf{Model} & \textbf{DTU2020} & \textbf{KUL2016} \\
\midrule
CNN & 56.2 ± 6.2 & 52.4 ± 3.2 \\
XANet & 50.0 ± 0.0 & \underline{68.2 ± 17.3} \\
DenseNet & 50.0 ± 0.0 & 63.9 ± 14.4 \\
DBPNet & \underline{58.3 ± 7.2} & 63.6 ± 10.6 \\
DARNet & 58.0 ± 8.7 & 64.3 ± 15.8 \\
ListenNet & 51.1 ± 2.9 & 65.2 ± 16.5 \\
MHANet & 50.7 ± 1.7 & 66.7 ± 14.4 \\
\textbf{MDFNet (ours)} & \textbf{60.7 ± 10.1} & \textbf{69.0 ± 17.9} \\
\bottomrule
\end{tabular}
\vspace{-6pt}
\caption{LOSO accuracy (\%) with 0.5-second windows. Variability is the sample standard deviation across test subjects.}
\label{TableLOSO}
\end{table}

\section{Conclusion}
MDFNet is a lightweight convolutional network that organizes EEG by frequency band, time, and electrode position, then progressively fuses the resulting features for auditory spatial attention decoding. On DTU2020 and KUL2016, it achieves the highest mean accuracy among the evaluated baselines under LTO evaluation at three window lengths and LOSO evaluation at 0.5 seconds, using 0.03M trainable parameters. Ablations support the band-resolved waveform input and concatenation connections, while regional and band-specific analyses reveal how restricted inputs affect decoding. These results support the value of explicit EEG structure and progressive cross-dimensional feature fusion under the evaluated trial- and subject-separated protocols.

\section{Acknowledgement}
This work was supported by the STI 2030---Major Projects (No. 2021ZD0201500), the High-performance Computing Platform of Peking University and the Biomedical Computing Platform of National Biomedical Imaging Center, Peking University.

\FloatBarrier
\clearpage
\let\originalthebibliography\thebibliography\renewcommand{\thebibliography}[1]{\originalthebibliography{#1}\setlength{\itemsep}{0pt}\setlength{\parsep}{0pt}}
\bibliographystyle{IEEEbib}
\bibliography{references}

\end{document}